%% file: main.tex
\documentclass[10pt,letterpaper]{article}
\usepackage[textwidth=6.75in,textheight=9in,top=1in,headheight=13pt,headsep=10pt,footskip=25pt]{geometry}
\usepackage{times}
\usepackage{microtype}

\usepackage{graphicx}
\usepackage{booktabs}
\usepackage{amsmath,amssymb,mathtools}
\usepackage{caption}
\usepackage{natbib}
\usepackage{fancyhdr}
\usepackage{balance}
\usepackage{xcolor}
\usepackage{hyperref}
\usepackage[capitalize,noabbrev]{cleveref}

\title{Where to Place a Rank-One Update in a Frozen Looped Language Model}
\author{Haoyuan Zhu\textsuperscript{1}\qquad Jie Zhang\textsuperscript{2,3,*}}
\date{}
\definecolor{linkink}{HTML}{184D70}
\hypersetup{
  pdftitle={Where to Place a Rank-One Update in a Frozen Looped Language Model},
  pdfauthor={Haoyuan Zhu and Jie Zhang},
  pdfsubject={Preprint},
  pdfkeywords={looped language models, representation finetuning, recurrent depth, arithmetic, paired evaluation},
  pdfdisplaydoctitle=true,
  colorlinks=true,
  allcolors=linkink
}
\setcitestyle{authoryear,round,citesep={;},aysep={,},yysep={;}}
\makeatletter
\renewcommand{\maketitle}{%
  \twocolumn[%
    \begin{minipage}{\textwidth}
    \centering
    \setlength{\parskip}{0pt}
    \parbox{.61\textwidth}{\centering\fontsize{19}{22}\selectfont\bfseries\@title\par}\par
    \vspace{10pt}
    {\large\bfseries\@author\par}
    \vspace{6pt}
    {\small
    \textsuperscript{1}School of Electronic and Electrical Engineering, University of Sheffield, Sheffield S10 2TN, UK\par
    \textsuperscript{2}R\&D Department, Ranplan Wireless Network Design Ltd., Cambridge CB23 3UY, UK\par
    \textsuperscript{3}R\&D Department, Cambridge AI+ Ltd., Cambridge CB23 3UY, UK\par
    \vspace{5pt}
    \textsuperscript{1}\,\href{mailto:hzhu51@sheffield.ac.uk}{\nolinkurl{hzhu51@sheffield.ac.uk}}%
    \qquad \textsuperscript{*}\,Corresponding author\enspace\href{mailto:jie.zhang@ranplanwireless.com}{\nolinkurl{jie.zhang@ranplanwireless.com}}\par}
    \vspace{10pt}
    \hrule height 0.5pt
    \end{minipage}
    \vspace{14pt}
  ]%
  \thispagestyle{plain}%
}
\renewcommand{\@seccntformat}[1]{\csname the#1\endcsname.\enspace}
\renewcommand{\section}{\@startsection{section}{1}{0pt}{-9pt plus -2pt minus -1pt}{2pt}{\large\bfseries\raggedright}}
\renewcommand{\subsection}{\@startsection{subsection}{2}{0pt}{-7pt plus -1pt minus -1pt}{1pt}{\normalsize\bfseries\raggedright}}
\makeatother
\renewenvironment{abstract}
  {\par{\centering\large\bfseries Abstract\par}\begingroup\leftskip=9pt\rightskip=9pt}
  {\par\endgroup\medskip}

\begin{document}
\maketitle
\input{sections/abstract.tex}
\input{sections/introduction.tex}
\input{sections/related.tex}
\input{sections/placement.tex}
\input{sections/design.tex}
\input{sections/addition.tex}
\input{sections/subtraction.tex}
\input{sections/conclusion.tex}
\clearpage
\setlength{\parskip}{5pt plus 1pt minus 1pt}
\balance
\pdfbookmark[1]{Impact Statement and AI Disclosure Statement}{statements}
\input{sections/statements.tex}
\pdfbookmark[1]{References}{references}

\input{main.bbl}
\onecolumn
\appendix
\input{sections/appendix.tex}
\end{document}

%% file: sections/abstract.tex
\begin{abstract}
Where should a trainable update act in a frozen language model that runs the same block twice?
We fit separate rank-one maps between the two loops of Ouro-1.4B and just before readout.
Each map has 4,096 trainable parameters, and the two runs for each seed share initial values, training batches and a schedule of 1,250 steps.
On 1,000 sealed addition problems, teacher-forced exact match averages 90.33\% between loops, 81.73\% before readout and 81.40\% without an update.
The earlier placement gains 8.60 percentage points over the later one across three training seeds, with a 95\% interval of 6.47 to 10.77 points from resampling problems and seeds.
On one NVIDIA A100, the updates take 379.45 seconds per seed on average between loops and 237.65 seconds before readout.
\end{abstract}

%% file: sections/introduction.tex
\section{Introduction}
\label{sec:intro}

Consider a language model that runs the same block twice before predicting the next digit of a sum. We can change each token's hidden state once. After the first loop, the change enters another round of attention. After the second, it goes directly to the output layer. Does it help to leave a loop after the intervention?

A small map can already change the ranking of tokens at readout \citep{wu2024reft}. In Ouro, intervening in the first loop can improve performance on chains of references \citep{arXiv:2609.36585}. Later loops can also overwrite local edits \citep{arXiv:2609.01924}. A comparison against a frozen baseline alone cannot tell us how much we gain by intervening early. It also leaves open whether a correction to the final state would solve the same problems.

\begin{figure}[t]
\centering
\includegraphics[width=\columnwidth]{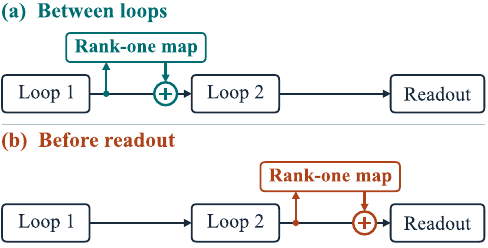}
\caption{Two placements in frozen Ouro-1.4B. Each loop ends in normalization. The branch adds a rank-one function of each normalized token state (a) before the second loop or (b) before the output layer. We fit a separate map in each panel. The loops share frozen weights.}
\label{fig:position}
\end{figure}

We compare the two placements in \cref{fig:position} on multi-digit addition. For each training seed the maps start from the same values and see the same batches. Each map is fitted where it will be used. Moving an already fitted map would test transfer to different states.

On 1,000 sealed additions, the update between loops raises teacher-forced exact match by 8.93 percentage points over two unmodified loops and by 8.60 points over the update before readout. Both differences are positive for each of three training seeds. The two maps require the same number of forward operations. Backpropagation through the second loop takes additional time.

A separate evaluation of previously trained biases yields 91.63\% on the same test. These biases act twice per token and underwent a search over learning rates and checkpoints. This result limits the comparison to a choice between the two placements of a single rank-one map.

Placement determines which frozen computations follow the update. A second choice determines which tokens the update can read. A map that pools the states of several tokens may see later answer digits during training. On previously evaluated subtractions, we vary the pooling rule during training and greedy generation in Huginn-0125 to separate these two uses of the rule.

\Cref{sec:prior} reviews related interventions. \Cref{sec:placement,sec:design} introduce the maps and the sealed test. \Cref{sec:addition} compares the placements and evaluates earlier biases separately. \Cref{sec:subtraction} examines pooling. \Cref{sec:conclusion} states the conclusions.

%% file: sections/related.tex
\section{Related Work}
\label{sec:prior}

\textbf{Computation across loops.}
A transformer can vary its depth by repeating a block of shared layers \citep{arXiv:1807.03819}. Ouro repeats the transformer layers before readout \citep{arXiv:2510.25741}. Huginn also feeds an input representation to each recurrence \citep{arXiv:2502.05171}. On graph walks, changing the state entering a frozen loop can alter which transition it implements \citep{wu2026shared}.

\textbf{Learning an intervention.}
Low-rank adaptation (LoRA) changes a weight matrix by a low-rank product \citep{arXiv:2106.09685}. Representation finetuning learns maps on hidden states \citep{wu2024reft}. We use a rank-one case of the DiReFT map in that work.

\citet{arXiv:2609.36585} apply LoRA only in the first loop of Ouro on a task that requires following reference chains. Subsequent unmodified loops extend the length of chain the model can follow. In a separate multi-hop question answering study, their Appendix G.4 compares layers 6 and 20 under schedules that include the last loop alone. These results motivate a comparison at the two normalized boundaries of a two-loop model. In our test each token receives one correction at either boundary.

\textbf{Adapting to depth.}
\citet{arXiv:2609.34218} regularize updates shared across loops. \citet{liu2026rectifying} adjust the direction and magnitude of recurrent updates for extrapolation to greater depths. \citet{oneill2026trading} compare separate adapters on unrolled blocks with a shared adapter. Our comparison fixes the backbone and depth.

\textbf{Reading and steering predictions.}
A probe can rank completed answers even when steering with it fails to improve generation \citep{arXiv:2607.18553}. LoopCD contrasts early and late logits during decoding \citep{yu2026loopcd}. \citet{arXiv:2609.01924} find that later loops can overwrite local edits in Ouro and that their effect in Huginn depends on timing. We measure whole-answer accuracy after fitting each placement to its own inputs.

%% file: sections/placement.tex
\section{A Rank-One Update at Two Boundaries}
\label{sec:placement}

\subsection{Where the update enters}
Bold lowercase letters denote column vectors. We use capitals for matrices and plain lowercase letters for scalar indices. Let $F$ denote one pass through the 24 shared layers of Ouro-1.4B, including the final normalization. For a sequence of $T$ tokens, $H_0\in\mathbb{R}^{d\times T}$ collects their frozen embeddings, with $d=2{,}048$. With no intervention the two states are $H_1=F(H_0)$ and $H_2=F(H_1)$. We write $\mathbf h_{k,t}$ for column $t$ of $H_k$. The frozen output matrix $W\in\mathbb{R}^{V\times d}$ maps each final state to logits over $V=49{,}152$ tokens.

Both loops share the causal mask and position indices.

We train two vectors $\mathbf a,\mathbf b\in\mathbb{R}^d$. The residual map at each valid token is
\begin{equation}
  U(\mathbf h)=\mathbf h+\mathbf b(\mathbf a^\top\mathbf h).
  \label{eq:rank}
\end{equation}
The added matrix $\mathbf b\mathbf a^\top$ has rank at most one and vanishes at initialization. The full map $U$ includes the identity. We use DiReFT with rank one and zero bias \citep[Eq.~3]{wu2024reft}. There are $2d=4{,}096$ trainable scalars. Rescaling $\mathbf a$ and inversely rescaling $\mathbf b$ leaves the map unchanged. We use the same map at each position and leave padding unchanged.

Let $U_1$ and $U_2$ act columnwise, with separately fitted vector pairs. The two logit matrices are
\begin{align}
  L_1 &= W F\bigl(U_1(H_1)\bigr), \label{eq:between}\\
  L_2 &= W U_2\bigl(F(H_1)\bigr). \label{eq:before}
\end{align}
The subscripts identify the loop after which the update acts. In \cref{eq:between}, the second loop sees the entire corrected prefix at every prediction. In \cref{eq:before}, the second loop runs on the original states. We apply no further normalization between the second correction site and $W$.

\subsection{What the output layer can change}
The final map in \cref{eq:before} has a useful restriction. Since the readout is linear, its logit change at position $t$ is
\begin{equation}
 (L_2-WH_2)_{:,t}
 = (\mathbf a_2^\top\mathbf h_{2,t})\,W\mathbf b_2 .
 \label{eq:direction}
\end{equation}
The scalar $\mathbf a_2^\top\mathbf h_{2,t}$ can depend on the entire prefix through $\mathbf h_{2,t}$. For fixed weights it multiplies the same vocabulary direction $W\mathbf b_2$ at every token. This restriction applies only to the change in logits. The original logits and the change in probabilities after softmax need not lie in that subspace.

Equivalently, the map acts as an effective output matrix
\begin{equation}
 W_{\rm eff}=W+(W\mathbf b_2)\mathbf a_2^\top .
 \label{eq:effective}
\end{equation}
Each column of $W_{\rm eff}-W$ lies in the column space of $W$. The comparison therefore covers a restricted family of readouts. Both identities hold in real arithmetic. The implementation rounds the corrected states to bfloat16 before the next operation.

Between loops, attention and feed-forward layers process the added vector. Causal attention lets a change at one token affect later predictions. The factorization in \cref{eq:direction} therefore need not hold for $L_1-WH_2$. The algebra gives no ordering of the two accuracies.

\subsection{Paired training}
For each training seed $s\in\{0,1,2\}$ we draw the entries of $\mathbf a$ independently from $\mathcal N(0,1/d)$ and set $\mathbf b$ to zero. We copy both vectors into the two runs, which therefore start with identical predictions. The runs share the full sequence of training batches and learning rates. Each has its own parameters and Adam state.

Let $\mathcal T_i$ index the digits of answer $i$ and $y_{it}$ be the reference token at position $t$. For a batch of $B$ rows we minimize
\begin{equation}
 \mathcal L=-\frac{1}{B}\sum_{i=1}^{B}
       \sum_{t\in\mathcal T_i}\log p_\theta(y_{it}\mid y_{i,<t}),
 \label{eq:loss}
\end{equation}
where the prefix includes the prompt and preceding answer digits. The distribution $p_\theta$ comes from the logits at $t-1$ and $\theta$ contains the two trainable vectors. We sum over digits before averaging over rows. The stopping check used for evaluation contributes no loss.

The training pool has 19,988 rows. For each of eight draws per step we sample an operand length uniformly from the ten lengths in \cref{sec:design}, then a row uniformly with replacement at that length. Each sampled row appears twice in adjacent positions, so $B=16$. Both runs use 1,250 updates with Adam and an initial learning rate of $0.001$ that decays by a cosine schedule to approximately $0.0001$. We take the last update for both placements and all seeds. We perform no learning-rate search for either placement.

%% file: sections/design.tex
\section{A Sealed Test of Addition}
\label{sec:design}

\subsection{Test problems}
We evaluate addition at 2, 3, 4, 5, 6, 7, 8, 10, 12 and 16 digits per operand. Each prompt contains three worked examples with the same operand length as the query. Before drawing the test set, we fix the training protocol, initializations, earlier controllers, primary comparisons and decision rule. We open the sealed set once for evaluation after all six placement runs and the development checks.

For each length we sample two integers independently and uniformly from the positive integers of that length. We retain the sampled order in the prompt. For exclusion we treat $a+b$ and $b+a$ as the same problem. We exclude 57,465 unordered pairs from documented historical data and additional reconstructed candidates. Of these, 52,840 fall within the ten test lengths. This includes all pairs in the recovered training pool and development set.

Separate random streams supply demonstrations and queries. We reserve 12 distinct candidate demonstrations per length and show the first three. We exclude all 120 candidates from the queries. We then draw 100 distinct queries at each length, for 1,000 in total. No query matches another query, a reserved example or a pair on the exclusion list. The resulting set covers operand lengths seen in training.

The exclusion list has a known limit. An earlier generator check used 2,000 problems without recording the seed. We cannot rule out overlap with those problems, unrecorded runs or pretraining. \Cref{app:inputs} gives the construction and the scope of the checks.

\subsection{Exact match and controls}
We use causal teacher forcing. The model receives the prompt and reference digits, with each digit predicted from the preceding position. The answer's initial space belongs to the prompt. All reference digits must be the top predictions. The top token after the final digit must also have a decoded string that does not start with a digit. We test the first character without stripping whitespace. An answer earns one point only if it passes both checks.

We run the same two-loop model without an update as the main baseline. The evaluation seed is 0 throughout. Each forward pass starts from the frozen embeddings, with identical initial states across methods for the same batch. After checking repeatability on development inputs, we evaluate the unmodified model once per test problem and share its result across all three seed pairs. We handle a four-loop reference in the same way.

In a separate comparison, we evaluate three existing open-loop controllers. Each adds a different learned 2,048-dimensional bias after each of the two loops, independent of the current token state. These controllers also have 4,096 parameters, but they intervene twice and went through learning-rate and checkpoint selection on earlier data. We evaluate the selected controllers as fixed predictors. Their scores cannot isolate a placement effect.

The six new maps, three earlier bias controllers and two unmodified baselines give eleven configurations. Each processes 31 batches of 32 problems and a final batch of eight. The 352 batch forward passes yield 11,000 scores in total. Reusing the two baselines across seeds gives 15,000 entries in the paired table. All 11,000 stop checks pass, so only the digit predictions distinguish the methods on this set.

\subsection{Paired differences and the decision rule}
For two methods $A$ and $B$, let $D_{is}$ be the exact-match indicator for $A$ minus that for $B$ on problem $i$ and training seed $s$. For an unmodified baseline its indicator is constant across $s$. With $N$ problems, the difference in percentage points is
\begin{equation}
 \widehat{\Delta}=\frac{100}{3N}
      \sum_{i=1}^{N}\sum_{s=0}^{2}D_{is}.
 \label{eq:delta}
\end{equation}
The $3N$ pairs reuse problems. Some also reuse a baseline prediction.

Following the principle of resampling crossed factors separately \citep{owen2012bootstrap}, we resample problems within operand length and resample training seeds. Each length retains its original number of problems. Each draw includes all methods and all three seeds for that problem. We draw three seeds with replacement and use the same triple across lengths. We enumerate all 27 ordered triples with equal weight and compute the distribution over problem draws by discrete convolution. We report its 2.5th and 97.5th percentiles as a crossed 95\% bootstrap interval. \Cref{app:intervals} also gives intervals conditional on the three fitted models.

Our prespecified rule requires the between-loop update to improve on both the two-loop baseline and the update before readout. Each difference must be positive for every seed and have a positive lower endpoint in its crossed 95\% interval. The comparison of open-loop biases with the two-loop baseline is separate. The four-loop result serves only as a descriptive reference. The length breakdown and the analysis excluding the longest problems are descriptive.

%% file: sections/addition.tex
\section{Addition Results}
\label{sec:addition}

\subsection{Comparing the two placements}
\Cref{tab:counts} reports exact match for each training seed. The update between loops reaches 90.33\%, compared with 81.73\% before readout and 81.40\% with no update. Its margin over the readout placement ranges from 81 to 90 more correct answers per 1,000 problems.

\begin{table}[t]
\caption{Ouro-1.4B on 1,000 sealed additions. Seed columns give correct answers under teacher forcing. The last column gives the mean exact-match rate. Two loops and Four loops denote unmodified baselines, each evaluated once per problem. Open loop uses two previously trained biases.}
\label{tab:counts}
\centering
\small
\begin{tabular*}{\columnwidth}{@{\extracolsep{\fill}}lrrrr@{}}
\toprule
Method & Seed 0 & Seed 1 & Seed 2 & Mean (\%)\\
\midrule
Between loops & 902 & 902 & 906 & 90.33\\
Before readout & 821 & 815 & 816 & 81.73\\
Two loops & \multicolumn{3}{c}{814 shared} & 81.40\\
\midrule
Open loop & 913 & 919 & 917 & 91.63\\
Four loops & \multicolumn{3}{c}{890 shared} & 89.00\\
\bottomrule
\end{tabular*}
\end{table}

\begin{table}[t]
\caption{Paired addition results. Wins and losses refer to the left method among 3,000 problem--seed pairs. Differences and crossed 95\% intervals are in percentage points. Two loops and four loops use no update. The placement rule uses the first two rows.}
\label{tab:tests}
\centering
\small
\begin{tabular*}{\columnwidth}{@{\extracolsep{\fill}}lrrr@{}}
\toprule
Comparison & Win/loss & Diff. & 95\% interval\\
\midrule
Between vs.\ two loops & 365/97 & 8.93 & [6.77, 11.13]\\
Between vs.\ readout & 359/101 & 8.60 & [6.47, 10.77]\\
\midrule
Open vs.\ two loops & 381/74 & 10.23 & [8.10, 12.40]\\
Open vs.\ four loops & 227/148 & 2.63 & [0.53, 4.73]\\
\bottomrule
\end{tabular*}
\end{table}

Both placement comparisons meet the prespecified rule. Against the unmodified two-loop model, the update between loops adds 88, 88 and 92 correct answers in seed order. Against the readout placement it adds 81, 87 and 90. The lower endpoints of the two intervals are 6.77 and 6.47 points, respectively (\cref{tab:tests}). These intervals reflect an empirical distribution with just three training seeds.

The placements make different errors. Both solve 2,351 problem--seed pairs and both miss 189. The between-loop update alone gets 359 pairs right, while the readout update alone gets 101 right. Counting each problem once, the between-loop update has more correct runs on 148 problems and fewer on 57. The placements have equal totals on 795 problems. Equal totals need not mean that the same seeds succeed.

\subsection{Where are the gains?}
\begin{figure}[t]
\centering
\includegraphics[width=\columnwidth]{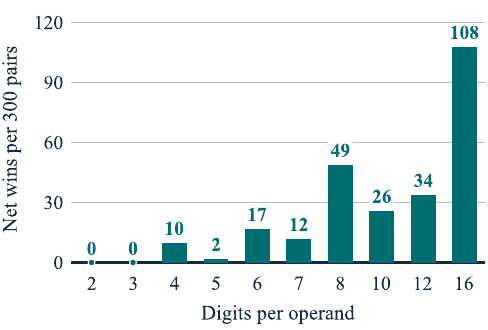}
\caption{Between loops versus before readout on addition. Each bar gives wins minus losses over 100 problems and three training seeds at that operand length. A net win is one additional exact match. Dots on the zero line indicate equal totals.}
\label{fig:digits}
\end{figure}

\Cref{fig:digits} separates the net gain by operand length. At two digits both placements solve all 300 problem--seed pairs. At three digits each solves 299, with one win and one loss apiece. With so few errors at the shorter lengths, even a perfect update could add at most one correct answer to these 600 pairs.

At 16 digits, exact match falls to $211/300$ between loops and $103/300$ before readout. The earlier placement wins 124 pairs and loses 16. This stratum alone contributes 108 of the 258 net wins. The gain does not increase monotonically with length. For instance, the difference is 49 at eight digits and 26 at ten. The counts depend both on the effect of the update and on the number of errors available to correct.

As a post hoc descriptive check, we omit the 16-digit problems. Across the remaining nine lengths the between-loop update wins 235 pairs and loses 85. The net difference is $150/2{,}700$, or 5.56 points. This subset was chosen after inspecting the results and does not enter the decision rule.

\subsection{The cost of training at each position}
The two placements require the same forward operations at a given batch shape. Across the three seeds we estimate $6.67\times10^{16}$ forward floating-point operations for each placement. Backpropagation differs. A gradient for the earlier map must pass through the second loop. A gradient for the later map ordinarily passes only through the frozen readout and the local update.

On one NVIDIA A100, the 1,250 updates take 379.45 seconds per seed on average between loops and 237.65 seconds before readout. The backward passes alone take 447.674 and 24.390 seconds, respectively, \emph{summed over three seeds}. Both totals include state-gradient checks every 50 steps. \Cref{app:resources} separates forward time, update time and device occupancy. We hold the number of training steps fixed, leaving the comparison at equal training time open.

\subsection{What does replacing one state show?}
After loop one, we replace the state at the last prompt token, where the model predicts the first digit. The replacement comes from the corresponding position of a different problem of the same length. We run the second loop and measure the drop in exact match on 300 development problems. The diagnostic requires a drop of at least 10 percentage points and at least twice its paired bootstrap standard error.

The between-loop models lose 45, 26 and 44 correct answers. The readout models lose 29, 26 and 31. Only seeds 0 and 2 for the first placement and seed 2 for the second meet both thresholds. The test changes one token state, whereas the trained update acts at every token. This result leaves the mechanism of the placement effect unresolved. All six models enter the sealed evaluation. \Cref{app:checks} gives the controls and per-seed drops.

\subsection{A separate test of the open-loop biases}
On the same new problems, the previously selected biases reach 91.63\% exact match. This is the highest observed score in \cref{tab:counts}. The biases act twice per token and benefited from an earlier search over learning rates and checkpoints. The difference from the two-loop baseline is 10.23 points (\cref{tab:tests}). This gain also varies with length. For example, at five digits the biases win six pairs and lose eight.

The descriptive difference between the biases and four unmodified loops is 2.63 points. This contrast was outside the placement criterion. We draw no conclusion about replacing four loops or reducing generation time. Teacher forcing supplies the preceding reference digits. We do not observe how an error changes a later prediction during decoding.

\subsection{What does the comparison identify?}
Fitting each map at its own boundary answers a practical question for a fixed training recipe. Given two loops and one correction per token, the earlier placement gives better exact match on this distribution. The matched hyperparameters need not be optimal for either placement. Changing the training time available to each map or tuning them separately could change the comparison.

The two placements also expose the parameters to different states and gradients. \Cref{eq:direction} limits the directions of the final logit change when the map acts just before readout. The accuracy difference cannot tell us how much of the gain comes from changing the state at the prediction position, propagating changes from earlier tokens or optimizing on a different input distribution. In particular, the larger difference on long additions does not establish that the update implements a carry procedure.

%% file: sections/subtraction.tex
\section{Which Tokens Can a Controller Use?}
\label{sec:subtraction}

The map in \cref{eq:direction} acts on each token separately. A controller that pools states over a teacher-forced input can transmit information about later digits to earlier positions, even with causal attention. We examine this possibility on subtraction with frozen Huginn-0125 at eight loops \citep{arXiv:2502.05171}. This separate experiment varies which tokens the controller can use.

\subsection{Global and prefix means}
Let $\mathbf u_{k,t}$ denote the state at position $t$ after the recurrent block at loop $k$, divided by its root mean square with a floor of $10^{-6}$. Suppress $k$ temporarily. For a right-padded sequence with $m$ valid positions define
\begin{equation}
 \mathbf g_t=\frac{1}{m}\sum_{j=1}^{m}\mathbf u_j,\qquad
 \mathbf p_t=\frac{1}{t}\sum_{j=1}^{t}\mathbf u_j .
 \label{eq:pool}
\end{equation}
Global pooling (G) uses $\mathbf g_t$ at every position. Prefix pooling (P) uses $\mathbf p_t$, including the current position. The controller concatenates the local vector with the chosen mean, applies a linear map to eight coordinates, a hyperbolic tangent and a linear map back to the state dimension. It adds the result after each loop. The eight sets of weights contain 1,013,760 parameters in total.

We train both rules by teacher forcing. The global mean can include the token being predicted and its suffix. For G, the sum of reference-token log scores is a training objective that lacks the usual interpretation as an autoregressive log likelihood. Detaching the features for backpropagation leaves this information path intact.

During greedy generation, all methods see only the prompt and their own output so far. At each step we tokenize that text again and recompute the full visible sequence without a cache. For the same input states the two means agree at the last position. At an earlier position G can read later tokens of this visible sequence. Those earlier states can affect the last position on the next loop, so the two rules may lead to different predictions.

\subsection{Crossing training and generation}
The first letter of a condition names the training rule and the second names the generation rule. For example, GP uses global pooling in training and prefix pooling in generation. Each fitted controller is evaluated under both generation rules. The primary contrast, PP minus GP, changes the training rule while keeping the generation rule fixed. Each model still generates its own prefix.

We compare the rules on 678 previously evaluated subtractions with nonnegative answers. From a historical set of 1,000 we remove 300 used for selection and 22 further queries matching the subtraction training pool. This leaves 48 problems with two-digit operands and 70 at each of the other nine lengths in \cref{sec:design}.

The exclusion applies to the question to be answered. We keep the three worked examples for each length to preserve the historical prompts. Two of these 30 demonstrations also occur as questions in the training pool. Both appear in every one of the 48 two-digit prompts. The four conditions therefore share this exposure.

For each of three seeds the two training runs use identical initial parameters, initial state tables and batch schedules. We use the same optimizer and step sizes as in \cref{sec:placement} and take step 1,250 for every run. At generation time we allow at most 20 greedy token predictions per answer. After removing surrounding whitespace we compare the complete output with the reference numeral. \Cref{app:feedback} describes the stopping rule and the previous evaluation.

\begin{table}[t]
\caption{Greedy exact match on 678 previously evaluated subtractions with Huginn-0125 at eight loops. Each row specifies training then generation pooling. G uses the whole current input and P uses the prefix at each token.}
\label{tab:huginn}
\centering
\small
\begin{tabular*}{\columnwidth}{@{\extracolsep{\fill}}lrrrrr@{}}
\toprule
Rule & Seed 0 & Seed 1 & Seed 2 & Total & Rate (\%)\\
\midrule
GG & 357 & 329 & 348 & 1,034 & 50.84\\
GP & 359 & 333 & 349 & 1,041 & 51.18\\
PG & 355 & 341 & 354 & 1,050 & 51.62\\
PP & 357 & 330 & 358 & 1,045 & 51.38\\
\bottomrule
\end{tabular*}
\end{table}

\begin{figure}[t]
\centering
\includegraphics[width=\columnwidth]{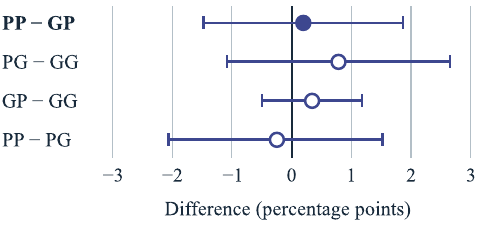}
\caption{Huginn-0125 at eight loops. Each row gives the difference in greedy exact match on subtraction, left rule minus right rule. The letters specify global (G) or prefix (P) pooling in training and then generation. The filled point marks the prespecified training comparison at fixed prefix generation. Bars give 95\% intervals from resampling 678 problems within length and three paired training seeds.}
\label{fig:pooling}
\end{figure}

\subsection{Training with the prefix mean}
\Cref{tab:huginn} gives the four scores. In the paired comparison of PP with GP, PP succeeds and GP fails on 62 problem--seed pairs. GP succeeds and PP fails on 58. The other 1,914 pairs have the same outcome. The difference in exact match is $4/2{,}034$, or $+0.20$ points, with a crossed 95\% interval of $[-1.47,1.87]$. The net counts by seed are $-2$, $-3$ and $+9$. The positive total depends on the third seed.

The other three intervals in \cref{fig:pooling} also include zero. With global generation, the training contrast PG minus GG is $+0.79$ points. Changing generation alone gives $+0.34$ points after global training and $-0.25$ points after prefix training. \Cref{tab:full} gives all intervals and seed-specific counts.

The four cells distinguish two ways a change in the controller can affect a prediction. Switching the training rule changes the fitted weights. Switching only the generation rule reuses the same weights, but can alter the visible prefix after the first different output. The small observed differences establish neither a consistent training advantage nor equivalence. They cannot quantify how access to later reference tokens affected an earlier teacher-forced score.

%% file: sections/conclusion.tex
\section{Conclusions}
\label{sec:conclusion}
On 1,000 sealed additions, a rank-one map between the two loops of frozen Ouro-1.4B gains 8.60 percentage points in teacher-forced exact match over a separately trained map before readout. The earlier placement takes longer to train at the same update count. The development checks leave the mechanism unresolved, and teacher forcing leaves decoding speed unmeasured. On previously evaluated subtractions with eight-loop Huginn-0125 and prefix pooling at generation, prefix training differs from global training by $+0.20$ points. The difference changes sign across seeds and does not establish a training advantage or equivalence.

%% file: sections/statements.tex
\section*{Impact Statement}
A frozen model can make different errors after a small update. Testing a deployed system therefore requires checking the attached map and the decoding procedure together. Teacher-forced exact match counts a wrong digit as a failure. It does not track later output after that error or measure decoding latency. Our arithmetic tests do not measure reliability in applications such as financial calculation.

\section*{AI Disclosure Statement}
We used generative AI tools to assist with code development, literature review, and manuscript editing.

%% file: sections/appendix.tex
\section{Training and Evaluation Details}
\label{app:inputs}

\subsection{Data and checkpoints}
\textbf{Prompt and training pool.}
Each worked example uses two lines.
\begin{quote}
\ttfamily Question: What is \{a\} + \{b\}?\\
Answer: \{sum\}
\end{quote}
Braces mark decimal placeholders. We separate three examples and the query with blank lines. The query ends after the space following the answer label. For subtraction we use the minus sign and omit the final space from the prompt.

We draw 2,000 training pairs per length as in \cref{sec:design}, cycling through lengths in ascending order. Python's random number generator uses seeds 7001 and 7002 for training demonstrations and queries, and 1 and 2 for development (30 queries per length). Four ordered pairs match training demonstration candidates and eight more match development queries. After removing those rows we retain 19,988 rows with 19,748 distinct ordered pairs.

We exclude 57,409 historical unordered pairs from both new test streams, plus 56 reconstructed candidates from two earlier checks whose exact seeds are unknown. In the smallest stratum, 3,038 of the 4,095 possible unordered two-digit pairs are excluded. We commit by hash to separate seeds for test demonstrations and queries. An earlier generator check used 250 problems at each length from one to eight digits. Its operands and altered-input controls remain unknown.

\textbf{Earlier biases.}
The open-loop vectors start at zero. The seed-0 search tested initial rates $0.001$, $0.003$, $0.01$ and then $0.03$. Checkpoints every 250 steps from step zero were ranked by development exact match, mean log score and then earliest step. All three selected models use $0.01$ and step 1,250. Historical batch order is inferred from the sampler. Both new placements have directly matched batch records.

\subsection{Implementation and resource use}
\label{app:resources}
We use Ouro-1.4B revision \texttt{574fa66c} and Huginn-0125 revision \texttt{bb6621b6}. The runs use PyTorch 2.7.1 with CUDA 12.8 and Transformers 4.56.2 on an NVIDIA A100 with 80 GB of memory. The backbone states use bfloat16. We compute the correction in float32 and keep trainable parameters and Adam moments in float32. For the new runs Adam uses $\beta_1=0.9$, $\beta_2=0.999$ and $\epsilon=10^{-8}$. For $j=1,\ldots,1250$ the step size is
\begin{equation}
  \eta_j=0.0001+0.00045\left[1+\cos\left(\pi(j-1)/1250\right)\right].
\end{equation}
Each trajectory uses 10,000 draws expanded to 20,000 rows. For either addition placement, the three trajectories together process 13,382,768 token positions including padding, 8,643,764 valid positions and 473,748 target digits. The final projection covers 533,748 positions, including one stop check per row. Our forward estimate counts matrix products and attention at padded batch shapes and the projection at the selected positions. It excludes gradient computation.

\begin{table}[ht]
\caption{Training time in seconds for three seeds combined. Each row covers 3,750 updates. The total includes data handling, gradient checks and optimizer steps. The last column divides the total by three. G and P specify the pooling rule during training.}
\label{tab:time}
\centering
\begin{tabular*}{\textwidth}{@{\extracolsep{\fill}}llrrrr@{}}
\toprule
Model & Trained update & Forward & Backward & Total & Mean per seed\\
\midrule
Ouro & Between loops & 680.390 & 447.674 & 1,138.359 & 379.45\\
Ouro & Before readout & 679.806 & 24.390 & 712.947 & 237.65\\
Huginn & Global (G) & 2,294.365 & 2,221.107 & 4,526.627 & 1,508.88\\
Huginn & Prefix (P) & 2,304.592 & 2,221.062 & 4,536.741 & 1,512.25\\
\bottomrule
\end{tabular*}
\end{table}

Including checkpointing, training takes 1,858.94 seconds for Ouro and 9,076.34 for Huginn (\cref{tab:time} covers updates only). Their evaluations take 137.04 and 2,865.61 seconds, respectively. The two processes run serially on one device for 2,166.21 and 14,048.18 seconds including diagnostics. Total allocation time is 4.65 hours including setup, teardown and one allocation without training. A separate ledger records 168.97 GPU hours across 81 earlier allocations including exploration. Neither allocation figure measures training time.

\clearpage
\section{Paired Resampling and Counts}
\label{app:intervals}
For each operand length $\ell$ let $I_\ell$ be the index set of its $n_\ell$ problems. For an ordered seed triple $r=(r_1,r_2,r_3)$ drawn with replacement from $\{0,1,2\}$, define $X_i(r)=\sum_{j=1}^3 D_{i,r_j}$. A single problem drawn in stratum $\ell$ contributes an integer between $-3$ and $3$ to the net count. Its shifted probability generating polynomial is
\begin{equation}
 P_{\ell,r}(z)=\frac{1}{n_\ell}\sum_{i\in I_\ell} z^{3+X_i(r)} .
\end{equation}
Conditional on $r$, the coefficient of $z^{3N+m}$ in $\prod_\ell P_{\ell,r}(z)^{n_\ell}$ gives the probability of net count $m$. We average these coefficients over the 27 triples and take the smallest counts whose cumulative probabilities reach 0.025 and 0.975. Multiplying by $100/(3N)$ gives the interval in points. The conditional interval uses $r=(0,1,2)$ alone. This calculation enumerates the empirical resampling distribution up to floating-point error. It does not remove uncertainty about the population of training runs represented by three seeds.

\begin{table}[ht]
\caption{Paired counts and differences in percentage points. Each seed column gives wins/losses for the left method. The standard deviation (SD) is over the three seed-specific differences. Fixed intervals resample problems within length. Crossed intervals also resample seeds. For addition, 2 and 4 denote unmodified models at those depths.}
\label{tab:full}
\centering
\small
\begin{tabular*}{\textwidth}{@{\extracolsep{\fill}}lrrrrrrr@{}}
\toprule
Left vs.\ right & Seed 0 & Seed 1 & Seed 2 & Diff. & SD & Fixed 95\% & Crossed 95\%\\
\midrule
Between vs.\ 2 & 123/35 & 117/29 & 125/33 & 8.93 & 0.23 & $[6.83,11.07]$ & $[6.77,11.13]$\\
Between vs.\ readout & 117/36 & 115/28 & 127/37 & 8.60 & 0.46 & $[6.60,10.63]$ & $[6.47,10.77]$\\
Open vs.\ 2 & 126/27 & 129/24 & 126/23 & 10.23 & 0.31 & $[8.17,12.33]$ & $[8.10,12.40]$\\
Open vs.\ 4 & 74/51 & 77/48 & 76/49 & 2.63 & 0.31 & $[0.60,4.67]$ & $[0.53,4.73]$\\
\midrule
PP vs.\ GP & 22/24 & 18/21 & 22/13 & 0.20 & 0.98 & $[-0.84,1.23]$ & $[-1.47,1.87]$\\
PG vs.\ GG & 25/27 & 30/18 & 29/23 & 0.79 & 1.04 & $[-0.44,2.02]$ & $[-1.08,2.65]$\\
GP vs.\ GG & 6/4 & 8/4 & 9/8 & 0.34 & 0.23 & $[-0.29,0.98]$ & $[-0.49,1.18]$\\
PP vs.\ PG & 18/16 & 11/22 & 24/20 & $-0.25$ & 1.20 & $[-1.38,0.88]$ & $[-2.06,1.52]$\\
\bottomrule
\end{tabular*}
\end{table}

\Cref{tab:full} shows why the sign of the mean can be misleading with three seeds. For PP versus GP, the first two differences sum to five fewer exact matches. The third seed contributes nine more. The crossed interval is wider than the interval conditional on the fitted models. Each interval concerns one contrast. The intervals make no simultaneous coverage claim.

\begin{table}[ht]
\caption{Net additional correct answers by operand length and comparison, left minus right. Each addition column contains 300 pairs. For subtraction, the two-digit column contains 144 pairs and each remaining column contains 210. The final column sums the ten signed counts.}
\label{tab:length}
\centering
\small
\begin{tabular*}{\textwidth}{@{\extracolsep{\fill}}lrrrrrrrrrrr@{}}
\toprule
Digits & 2 & 3 & 4 & 5 & 6 & 7 & 8 & 10 & 12 & 16 & Total\\
\midrule
Between vs.\ 2 & 0 & 2 & 6 & 3 & 18 & 14 & 50 & 35 & 46 & 94 & 268\\
Between vs.\ readout & 0 & 0 & 10 & 2 & 17 & 12 & 49 & 26 & 34 & 108 & 258\\
Open vs.\ 2 & 0 & 1 & 0 & $-2$ & 27 & 18 & 48 & 47 & 74 & 94 & 307\\
Open vs.\ 4 & 0 & 1 & $-12$ & $-8$ & 15 & 6 & 9 & 8 & 35 & 25 & 79\\
\midrule
PP vs.\ GP & $-2$ & $-7$ & $-1$ & $-3$ & 10 & 3 & 0 & 1 & 5 & $-2$ & 4\\
PG vs.\ GG & $-1$ & $-3$ & 2 & 1 & 11 & 2 & $-3$ & 3 & 2 & 2 & 16\\
GP vs.\ GG & 0 & 0 & 1 & 0 & 0 & $-1$ & 3 & 2 & 1 & 1 & 7\\
PP vs.\ PG & $-1$ & $-4$ & $-2$ & $-4$ & $-1$ & 0 & 6 & 0 & 4 & $-3$ & $-5$\\
\bottomrule
\end{tabular*}
\end{table}

\Cref{tab:length} counts every problem three times, once per seed. To recover a contrast without retaining any problem identifiers, it suffices to count, within each length, the frequency of each six-bit pattern of paired successes. Each pattern lists the three seeds for the left method followed by the same seeds for the right method. There are at most 64 patterns per length. These frequencies retain the dependence between the two arms and between seeds on the same problem.

\clearpage
\section{Development Checks}
\label{app:checks}

We compare exact match after the first loop and the final loop on 300 development problems under teacher forcing. A gain must be at least ten percentage points and twice its paired standard error. As a control, we replace the operands with new operands of the same length that yield a different answer and keep the original reference. The control gain must be at most five points and trail the original gain by at least ten points. On Ouro, all six original gains are at least 47.33 points. The gains with the altered operands are zero.

\begin{table}[ht]
\caption{Ouro development check on 300 additions. The three middle counts give correct answers after loop one, after loop two, and after loop two with the first-digit prediction state replaced at the end of loop one. Drop and standard error (SE) are in percentage points. The last column applies both thresholds to the drop.}
\label{tab:swap}
\centering
\begin{tabular*}{\textwidth}{@{\extracolsep{\fill}}lrrrrrrc@{}}
\toprule
Placement & Seed & Loop 1 & Loop 2 & Replaced & Drop & SE & Pass\\
\midrule
Between loops & 0 & 108 & 270 & 225 & 15.00 & 2.27 & Yes\\
Between loops & 1 & 104 & 270 & 244 & 8.67 & 1.87 & No\\
Between loops & 2 & 105 & 268 & 224 & 14.67 & 2.17 & Yes\\
Before readout & 0 & 104 & 249 & 220 & 9.67 & 2.23 & No\\
Before readout & 1 & 104 & 246 & 220 & 8.67 & 2.24 & No\\
Before readout & 2 & 104 & 252 & 221 & 10.33 & 2.18 & Yes\\
\bottomrule
\end{tabular*}
\end{table}

For \cref{tab:swap} we shuffle problems within each length and assign the next problem in cyclic order as the donor. Each donor provides its state at the last prompt position. We replace only that state, leave every other position unchanged and run loop two. The only eligible intervention in this two-loop check is the swap after loop one. Its drop must reach ten points and twice its paired standard error. For the development checks we estimate standard errors by 1,000 paired resamples of the 300 problems without stratification. These resamples are separate from the final intervals in \cref{app:intervals}.

The development comparison uses the update whenever its site has been reached. At loop one the between-loop models have applied the map and the readout models have yet to do so. The three readout runs therefore have the same first-loop count. The final scores after replacement measure sensitivity to a donor state. A donor can take the calculation outside the states normally reached by that problem.

For Huginn we allow a swap at the corresponding position or a reset of the entire recurrent state to its initial value after any of loops one through seven. We then run the remaining loops. All six controllers meet the gain and altered-input criteria. At least one intermediate intervention meets both drop thresholds in every run. \Cref{tab:resets} gives all ties for the largest drop. The strongest effect does not identify a unique step.

\begin{table}[ht]
\caption{Huginn development checks on 300 earlier subtractions. G and P specify pooling during training and the teacher-forced check. Counts are exact matches. Swap 7 replaces the state at the first prediction site after loop seven. Every reset listed in the last column reduces the final count to zero.}
\label{tab:resets}
\centering
\begin{tabular*}{\textwidth}{@{\extracolsep{\fill}}lrrrrl@{}}
\toprule
Rule & Seed & Loop 1 & Loop 8 & Swap 7 & Tied resets after loops\\
\midrule
G & 0 & 0 & 163 & 42 & 6, 7\\
P & 0 & 0 & 170 & 42 & 6, 7\\
G & 1 & 0 & 159 & 39 & 6, 7\\
P & 1 & 0 & 167 & 42 & 6, 7\\
G & 2 & 0 & 170 & 51 & 5, 6, 7\\
P & 2 & 0 & 170 & 47 & 5, 6, 7\\
\bottomrule
\end{tabular*}
\end{table}

For this diagnostic the teacher-forced G controller can use the entire reference answer. The table reports whether a perturbation changes that score. The greedy comparison in \cref{tab:huginn} uses the model's own output and different questions. None of the checks changes the choice of step 1,250 for the final evaluation.

Every 50 updates we record gradients with respect to the states entering the first and final loops. We mask padding, take the norm for each row and average across rows. In all 150 checks per model, the first mean exceeds $10^{-3}$ times the last. These measurements check that gradients reach the earlier state. They do not establish which information the model carries across loops.

\clearpage
\section{Feedback and the Subtraction Evaluation}
\label{app:feedback}

\subsection{Training the feedback maps}
The recurrent state of Huginn has width $h=5{,}280$. A frozen input network processes the tokens. At each loop, the recurrent block receives both its previous state and the input representation. For each seed we draw a $4{,}096\times h$ table from a normal distribution truncated at three standard deviations, using the model's initialization and embedding scales. Row $t$ initializes position $t$ in every sequence. We mask padding with zeros. The table stays fixed throughout training and generation, including all four conditions for that seed. Changing the seed changes both the training run and the initial states. Their contributions to variation across seeds cannot be separated here.

Let $\mathbf x_{k,t}$ be the state immediately after the recurrent block at loop $k$ and position $t$. For $k=1,\ldots,8$ we compute the local feature and the corrected state in two steps. The local feature divides the state by its root mean square with a lower bound on the denominator.
\begin{equation}
 \mathbf u_{k,t}=\frac{\mathbf x_{k,t}}{\max\!\left(10^{-6},\|\mathbf x_{k,t}\|_2/\sqrt h\right)}.
\end{equation}
The controller concatenates this feature with the selected mean $\mathbf m_{k,t}$ from \cref{eq:pool} and adds the resulting correction.
\begin{equation}
 \widetilde{\mathbf x}_{k,t}=\mathbf x_{k,t}
 + B_k\tanh\!\left(A_k[\mathbf u_{k,t};\mathbf m_{k,t}]\right),
 \qquad A_k\in\mathbb R^{8\times 2h},\quad B_k\in\mathbb R^{h\times 8}.
\end{equation}
Brackets denote concatenation. Each $A_k$ starts with independent Gaussian entries of variance $1/(2h)$ and each $B_k$ starts at zero. The normalized features and their means are detached in backward passes. Gradients still propagate through the direct state path and the trainable maps. After the last correction the model applies normalization, its output blocks and a final normalization before projecting to logits.

The training pool starts with 2,000 pairs per length and orders the operands to give nonnegative differences. Removing nine rows matching candidate training demonstrations and 15 matching selection queries leaves 19,976 rows with 19,560 distinct pairs. We sample eight rows with replacement and duplicate each row as in the addition experiment. The batch order and step sizes match within each seed. The loss sums reference-token negative log scores over each answer and averages over rows, with the same distinction between G and P as in \cref{sec:subtraction}. The four evaluation cells reuse the six final controllers. Each cell has three runs of 43 batches with at most 16 problems per batch. The last batch contains six problems. This gives 516 batches across the four cells. An active sequence can require several forward passes to complete its answer.

\subsection{Greedy stopping}
We tokenize the full visible text at each step and decode the single highest-scoring token into a string. For the stopping test we remove surrounding whitespace from that fragment. Before the answer begins, blank fragments may accumulate and a nonblank fragment must begin with a digit. Once the answer has begun, a blank or a fragment whose first character is not a digit ends the answer without being appended. Otherwise we append the original fragment. At the limit of 20 predictions we score the accumulated text. In all cases we strip surrounding whitespace from the complete answer and require equality with the reference. Of 8,136 generated answers, 8,093 stop on the fragment rule and 43 reach the limit. The counts reaching the limit for GG, GP, PG and PP are 12, 9, 10 and 12, respectively.

\subsection{What two earlier checks can show}
In a separate greedy evaluation on these 678 problems, the eight-loop bias controllers had 291, 281 and 308 correct answers, or $880/2{,}034$ (43.26\%). They used 42,240 parameters, an initial learning rate of $0.003$ and development-selected checkpoints at steps 1,250, 1,000 and 1,250. PP scores 8.11 percentage points higher across runs. The parameter count, fitting procedure and controller all differ. This historical comparison cannot isolate the effect of pooling.

A separate check uses a single development input and an earlier seed-0 feedback controller. Under teacher forcing we replace the token at position 74 and inspect the distribution read at position 71 for the prediction at position 72. Positions are zero-based. With all other inputs and weights fixed, the largest absolute change in log probability across vocabulary entries at that read position is 0.187326 with G and zero with P. The top prediction stays unchanged in both cases.

This example shows that the older controller can transmit information about a later token to an earlier prediction under G. It gives no estimate of the change in aggregate accuracy and does not measure the suffix sensitivity of the six newly trained controllers.